\documentclass{article}
\usepackage{arxiv}
\renewcommand{\undertitle}{}
\renewcommand{\headeright}{}
\usepackage[T1]{fontenc}
\usepackage{graphicx}
\usepackage{booktabs,tabularx}
\usepackage[hidelinks,pdfauthor={Olgierd Unold},pdftitle={A Living Bibliography of Learning Classifier Systems}]{hyperref}

\title{A Living Bibliography of Learning Classifier Systems}
\author{%
    Olgierd Unold \href{https://orcid.org/0000-0003-4722-176X}{\includegraphics[scale=0.06]{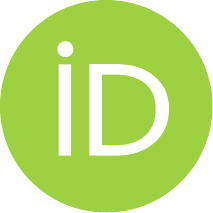}}\thanks{\url{https://ounold.github.io/}} \\
    Department of Computer Engineering \\
    Wrocław University of Science and Technology \\
    Wyb. Wyspiańskiego 27, 50-370 Wrocław, Poland \\
    \texttt{olgierd.unold@pwr.edu.pl}%
}
\date{}

\begin{document}
\maketitle
\setcounter{footnote}{0}

\begin{abstract}
The most extensive earlier bibliography of learning classifier systems (LCSs) covers publications up to 2014. Subsequent reviews have largely concentrated on particular research topics or short periods. We present a living bibliography of LCSs intended to cover the field from its origins to the present day. The 25 earlier bibliographies and reviews that we examined list 1,209 distinct LCS-related publications. Bibliographic databases were also searched, citations were followed and authors' publication lists were checked. The search strategy, eligibility criteria and record selection process are reported following adapted PRISMA guidelines. The resulting collection comprises 3,144 records, of which 1,935 do not appear in any of these earlier lists. The bibliography is publicly available on GitHub, with downloadable files, and is updated as new publications and errors are identified. 
\end{abstract}

\section{Introduction}
We adopt Holland's definition of learning classifier systems (LCSs): ``Classifier systems are parallel, rule-based systems designed to be amenable to modification by learning algorithms''~\cite[p.~204]{h.hollandMathematicalFrameworkStudying2005}.

LCSs can be traced back to the \emph{broadcast language} that John H. Holland introduced in 1975~\cite{hollandAdaptationNaturalArtificial1975a}. In the 1992 edition of the book~\cite{hollandAdaptationNaturalArtificial1992}, Holland wrote that he had introduced classifier systems in his 1976 chapter \emph{Adaptation}~\cite{P-358e942e-94c8-50ca-8b2b-85acdcf159e4} and given them their standard form in his 1980 article~\cite{P-1b5c4bb9-d70a-58ef-8a81-5a5eccd3b27f}.
In a one-page note published in June 1977, Holland and Judith S. Reitman called the interacting production rules of their cognitive system \emph{classifiers}~\cite{hollandCognitiveSystemsBased1977}. Their 1978 chapter described Cognitive System One (CS-1) in detail~\cite{hollandCognitiveSystemsBased1978}. A performance algorithm selected the condition--action rules that governed the system's behaviour. A learning algorithm tracked each rule's contribution to reward. A genetic algorithm retained variants of successful rules and generated new candidates~\cite{hollandCognitiveSystemsBased1977,hollandCognitiveSystemsBased1978}.
Holland called these architectures \emph{classifier systems}, abbreviated in the literature as CS~\cite{goldbergProbabilityMatching1990} or CFS~\cite{hollandStudyingComplexAdaptive2006}. Related terms included \emph{cognitive systems}~\cite{hollandCognitiveSystemsBased1977}, \emph{adaptive agents}~\cite{hollandArtificialAdaptiveAgents1991} and \emph{genetics-based machine learning systems}~\cite{goldbergProbabilityMatching1990}; see also~\cite{urbanowiczLearningClassifierSystems2009}. Holland's \emph{bucket brigade} algorithm assigned credit to rules in a sequence~\cite{hollandGeneticAlgorithmsAdaptation1984}. Bull suggests that Goldberg may have been the first to add the word \emph{learning}, in 1985~\cite{bullBriefHistoryLearning2015}. Urbanowicz and Moore date the adoption of the full term to the late 1980s. They link the revival of interest in the field to Q-learning and to Stewart W. Wilson's ZCS~\cite{wilsonZCSZerothLevel1994} and XCS~\cite{wilsonClassifierFitnessBased1995}, introduced in 1994 and 1995~\cite{urbanowiczLearningClassifierSystems2009}. In 2000, Holland and ten co-authors examined the scope of the term in \emph{What Is a Learning Classifier System?}~\cite{hollandWhatLearningClassifier2000}.

Several decades of research on LCSs have produced a substantial literature on algorithms, methods and applications. The work is scattered across journals, conference proceedings and other sources, making relevant publications difficult to find and access. Any static bibliography soon falls out of date. We therefore aim to establish one that can be updated, with particular emphasis on breadth of coverage, consistency of bibliographic records and systematic incorporation of newly published research. By \emph{living}, we mean that we add and correct records as new publications and errors are identified. This resource is intended to provide a reliable bibliographic foundation for the LCS research community and to support further initiatives aimed at analysing and organising knowledge in this field.

\section{Earlier LCS bibliographies and reviews}
Few bibliographies have attempted to cover the field as a whole. The largest, Kovacs's online catalogue~\cite{kovacsOnlineLCSBibliography}, lists no work published after 2014. More recent surveys cover specific topics or short periods.

Wilson and Goldberg reviewed classifier systems in 1989~\cite{wilsonCriticalReviewClassifier1989}. A decade later, Kovacs and Lanzi issued their bibliography as a technical report~\cite{kovacsLearningClassifierSystems1999}. The bibliography appeared in 2000~\cite{kovacsLearningClassifierSystems2000} alongside Lanzi and Riolo's review of the preceding decade~\cite{lanziRoadmapLastDecade2000}. Kovacs and Lanzi expanded the bibliography in 2001~\cite{kovacsBiggerLearningClassifier2001}.
Holmes et al. surveyed models and applications in 2002~\cite{holmesLearningClassifierSystems2002}. In 2003, Kovacs updated the bibliography~\cite{kovacs2003LearningClassifier2003}, while Lanzi and Riolo reviewed research trends~\cite{lanziRecentTrendsLearning2003}. Kovacs compiled a separate bibliography of applications in 2004~\cite{kovacsBibliographyRealWorldClassifier2004}.
General surveys followed in 2007~\cite{sigaudLearningClassifierSystems2007}, 2008~\cite{lanziLearningClassifierSystems2008,bacarditLearningClassifierSystems2008} and 2009~\cite{urbanowiczLearningClassifierSystems2009}. Kovacs's online catalogue and his 2003 bibliography are the two largest compilations to date.
Bacardit and Llorà reviewed large-scale data mining with genetics-based machine learning in 2013~\cite{bacarditLargeScaleDataMining2013}, and Urbanowicz and Moore reviewed the use of LCSs in biomedical data mining in 2014~\cite{urbanowiczLearningClassifierSystems2014}. In 2015, Bull traced the development of LCSs from CS-1 to XCS~\cite{bullBriefHistoryLearning2015}, while Shoeleh et al. surveyed knowledge representation~\cite{shoelehKnowledgeRepresentationLearning2015}. Later surveys examined the use of LCSs in games in 2017~\cite{shafiSurveyLearningClassifier2017} and XCS theory in 2019~\cite{patzelSurveyFormalTheoretical2019}.

The workshop reviews published in the \emph{Genetic and Evolutionary Computation Conference (GECCO) Companion} cover research since the International Workshop on Learning Classifier Systems (IWLCS) 2019. The early reviews appeared annually and covered 2019--20, 2020--21 and 2021--22~\cite{patzelOverviewLCSResearch2020,patzelOverviewLCSResearch2021,heiderOverviewLCSResearch2022}. Subsequent reviews appeared at two-year intervals. By then, IWLCS had been renamed the International Workshop on Evolutionary Rule-based Machine Learning (IWERL). Siddique et al. covered the period 2022--24~\cite{siddiqueSurveyLearningClassifier2024}, and Schönberner et al. broadened the scope of the 2024--26 review to include the wider field of evolutionary rule-based machine learning~\cite{schonbernerRecentAdvancesEvolutionary2026}.

\begin{table}[!htbp]
\caption{LCS works in bibliographies and in the reference lists of reviews}
\label{tab:lcs-references}
\small
\makebox[\linewidth][c]{\begin{tabular}{@{}llrr@{}}
\toprule
Years & Authors (year) & \shortstack{Total\\entries} & \shortstack{LCS-related\\works$^{\dagger}$}\\
\midrule
1975--1989 & Wilson \& Goldberg (1989)~\cite{wilsonCriticalReviewClassifier1989} & 35 & 28\\
1975--2000 & Kovacs \& Lanzi (1999)~\cite{kovacsLearningClassifierSystems1999} & 463 & 360\\
1975--2000 & Kovacs \& Lanzi (2000)~\cite{kovacsLearningClassifierSystems2000} & 467 & 364\\
1975--2002 & Lanzi \& Riolo (2000)~\cite{lanziRoadmapLastDecade2000} & 166 & 124\\
1975--2001 & Kovacs \& Lanzi (2001)~\cite{kovacsBiggerLearningClassifier2001} & 633 & 486\\
1986--2002 & Holmes et al. (2002)~\cite{holmesLearningClassifierSystems2002} & 34 & 31\\
1975--2004 & Kovacs (2003)~\cite{kovacs2003LearningClassifier2003} & 749 & 572\\
1975--2002 & Lanzi \& Riolo (2003)~\cite{lanziRecentTrendsLearning2003} & 203 & 157\\
1983--2003 & Kovacs (2004)~\cite{kovacsBibliographyRealWorldClassifier2004} & 76 & 62\\
1975--2006 & Sigaud \& Wilson (2007)~\cite{sigaudLearningClassifierSystems2007} & 91 & 56\\
1975--2008 & Lanzi (2008)~\cite{lanziLearningClassifierSystems2008} & 287 & 224\\
1975--2009 & Bacardit et al. (2008)~\cite{bacarditLearningClassifierSystems2008} & 122 & 101\\
1975--2009 & Urbanowicz \& Moore (2009)~\cite{urbanowiczLearningClassifierSystems2009} & 266 & 231\\
1978--2012 & Bacardit \& Llorà (2013)~\cite{bacarditLargeScaleDataMining2013} & 143 & 54\\
1975--2014 & Kovacs (2014)$^{\ddagger}$~\cite{kovacsOnlineLCSBibliography} & 954 & 743\\
1975--2012 & Urbanowicz \& Moore (2014)~\cite{urbanowiczLearningClassifierSystems2014} & 136 & 64\\
1975--2014 & Bull (2015)~\cite{bullBriefHistoryLearning2015} & 121 & 92\\
1976--2009 & Shoeleh et al. (2015)~\cite{shoelehKnowledgeRepresentationLearning2015} & 111 & 90\\
1975--2015 & Shafi \& Abbass (2017)~\cite{shafiSurveyLearningClassifier2017} & 129 & 80\\
1976--2019 & Pätzel et al. (2019)~\cite{patzelSurveyFormalTheoretical2019} & 72 & 68\\
\midrule
2019--2020 & Pätzel et al. (2020)~\cite{patzelOverviewLCSResearch2020} & 45 & 44\\
1995--2022 & Pätzel et al. (2021)~\cite{patzelOverviewLCSResearch2021} & 51 & 50\\
1997--2022 & Heider et al. (2022)~\cite{heiderOverviewLCSResearch2022} & 50 & 46\\
1978--2024 & Siddique et al. (2024)~\cite{siddiqueSurveyLearningClassifier2024} & 67 & 61\\
1995--2026 & Schönberner et al. (2026)~\cite{schonbernerRecentAdvancesEvolutionary2026} & 90 & 75\\
\bottomrule
\end{tabular}}

$^{\dagger}$ This count excludes non-LCS works, master's theses, non-English publications, edited volumes, posters, conference presentations and duplicates. 
\par $^{\ddagger}$ The year 2014 refers to the latest work in the catalogue. The date of the last revision is unknown.
\end{table}

\hyperref[tab:lcs-references]{Table~\ref*{tab:lcs-references}} lists the 25 earlier bibliographies and reviews. The years are those of the earliest and latest LCS works in each source, except for Pätzel et al.~(2020), for which they give the review period. We use the issue year for journal articles and the original publication year for reprints. An article cited as \emph{in press} may therefore postdate the review. The last column counts each LCS work once per source, including works cited only as background. An occurrence is one appearance of a publication in a list. Across the 25 lists, the 4,263 occurrences correspond to 1,209 distinct works.

\section{Collection and selection}
\subsection{Sources and search strategy}
\label{sec:sources}
Between 30 September and 26 December 2026, 24 bibliographic databases and search interfaces were searched: OpenAlex, Semantic Scholar, Scopus, Web of Science, ScienceDirect, IEEE Xplore, Google Scholar, Springer Nature, Scite, Crossref, DBLP, CiNii, DataCite, OpenAIRE, OSTI, zbMATH Open, HAL, arXiv, DOAJ, J-STAGE, NASA NTRS, EBSCOhost and ProQuest Dissertations \& Theses Global.\footnote{\raggedright OpenAlex: \url{https://openalex.org/}; Semantic Scholar: \url{https://www.semanticscholar.org/}; Scopus: \url{https://www.scopus.com/}; Web of Science: \url{https://www.webofscience.com/}; ScienceDirect: \url{https://www.sciencedirect.com/}; IEEE Xplore: \url{https://ieeexplore.ieee.org/}; Google Scholar: \url{https://scholar.google.com/}; Springer Nature: \url{https://dev.springernature.com/}; Scite: \url{https://scite.ai/}; Crossref: \url{https://www.crossref.org/}; DBLP: \url{https://dblp.org/}; CiNii: \url{https://cir.nii.ac.jp/}; DataCite: \url{https://commons.datacite.org/}; OpenAIRE: \url{https://explore.openaire.eu/}; OSTI: \url{https://www.osti.gov/}; zbMATH Open: \url{https://zbmath.org/}; HAL: \url{https://hal.science/}; arXiv: \url{https://arxiv.org/}; DOAJ: \url{https://doaj.org/}; J-STAGE: \url{https://www.jstage.jst.go.jp/}; NASA NTRS: \url{https://ntrs.nasa.gov/}; EBSCOhost: \url{https://about.ebsco.com/products/ebscohost-research-platform}; ProQuest Dissertations \& Theses Global: \url{https://about.proquest.com/en/products-services/pqdtglobal/}.} \hyperref[tab:sources]{Table~\ref*{tab:sources} in Appendix~\ref*{app:search}} gives the counts for the ten interfaces in which the initial phrases were searched. Springer Nature accounts for two of the 24 interfaces because it provides separate application programming interfaces (APIs) for metadata and for open-access content. The Metadata API covers the publisher's journal articles and book chapters, whereas the Open Access API is limited to open-access publications. All four publications found through the Open Access API were also found through the Metadata API.

The five initial search phrases were \emph{learning classifier system}, \emph{learning classifier systems}, \emph{anticipatory classifier}, \emph{accuracy-based classifier} and \emph{xcs classifier system}. A further 24 phrases covered individual algorithms, variants and related approaches. \hyperref[tab:phrases]{Table~\ref*{tab:phrases} in Appendix~\ref*{app:search}} lists these 29 phrases. They were used in OpenAlex, Google Scholar, Semantic Scholar, Scopus, Web of Science, ScienceDirect, IEEE Xplore and the Springer Nature interfaces, as were two general phrases, \emph{classifier system} and \emph{classifier systems}.

The remaining queries were interface-specific, that is, written separately for each interface. They combined the general phrases with terms such as \emph{genetic algorithm} and \emph{reinforcement learning}, or used \emph{fuzzy classifier system}, names of algorithms, \emph{bucket brigade}, the Michigan and Pittsburgh approaches and \emph{genetics-based machine learning} (\hyperref[tab:queries]{Table~\ref*{tab:queries} in Appendix~\ref*{app:search}}). These queries were run in every interface except Scite and Springer Nature. In DBLP, the titles in the data dump were searched. EBSCOhost and ProQuest Dissertations \& Theses Global were searched with one combined query each.

Citations were also traced. In OpenAlex, the works citing publications in the collection were retrieved, as were the works cited in these publications, in most cases only if at least two of them cited the work; in Scite, citing and cited works were retrieved for selected publications. For authors with at least three publications in the collection, the publication lists in the DBLP data dump were used: the listed works that had a DOI and had not already been retrieved were obtained from OpenAlex.

The phrase searches in OpenAlex, Google Scholar, Scopus and Web of Science were limited to publications in English. The Springer Nature interfaces were searched by keyword only. Several interfaces returned only part of their results (\hyperref[app:search]{Appendix~\ref*{app:search}}). For the phrases with the most results, Google Scholar made available only part of the results it reported.

Sources other than database searches are described in \hyperref[app:additional]{Appendix~\ref*{app:additional}}. The 25 lists in \hyperref[tab:lcs-references]{Table~\ref*{tab:lcs-references}} overlap with these sources.

\subsection{Eligibility, record matching and record descriptions}
Publications were eligible if they describe, analyse or apply LCSs, including work on their history and their use in larger systems. Holland's definition also covers rule-based systems that are not usually regarded as LCSs. We therefore considered whether a system had been developed or discussed as an LCS in the literature. The English-language bibliography excludes works unrelated to LCSs, master's theses and other student work below doctoral level, publications whose main text is not in English, edited volumes as a whole, posters and conference presentations. Individual chapters and conference papers were assessed separately.

Papers were excluded if their only link to LCSs was a fuzzy rule-based classifier derived from the genetics-based machine learning approach of Ishibuchi et al.~\cite{ishibuchiFuzzyGBML1999}. We included fuzzy classifier systems that combine credit assignment among rules with genetic rule discovery, following Valenzuela-Rendón~\cite{valenzuelaRendonFuzzyClassifierSystem1991}. The terms ``Michigan'' and ``Pittsburgh'' alone did not establish LCS relevance.

Duplicate records were identified and combined by comparing DOIs, titles, author order and publication years across sources. A report or preprint was normally retained separately from a later publication if the titles or authorship differed after transcription errors and differences in citation style had been accounted for, unless other evidence showed that they were the same work.

The bibliographic descriptions of the records in the collection were also checked against the publications themselves, where we had their full texts, and against Crossref, DBLP and library catalogue records. Misspelt author names were corrected, the order of given and family names was restored and initials were replaced with full given names where a source gave them. Where sources disagreed about the year, we used the year of publication reported by the publisher. Truncated titles and subtitles were restored, and transcription errors, markup and chapter numbers were removed from titles. Each proceedings volume and book was given a single name, and missing editors, series, volume and issue numbers, page ranges, publishers, institutions and ISBNs were added. The publication type and the kind of thesis were determined where they were missing. A description was changed only when a source supported the new value.

\subsection{Selection and coverage}
\label{sec:selection}
The search and selection process is reported following PRISMA 2020~\cite{pagePRISMA2020Statement2021} and PRISMA-S~\cite{rethlefsenPRISMAS2021}, which we adapted. \hyperref[tab:selection]{Table~\ref*{tab:selection}} summarises the flow of records reconstructed from search logs, screening records and our decisions. A record describes one publication.

The 29 phrases and the citation searches in Scite yielded 10,846 distinct records, each counted once per search interface (\hyperref[tab:sources]{Table~\ref*{tab:sources}}). With 3,300 records from other sources (\hyperref[app:additional]{Appendix~\ref*{app:additional}}), 14,146 records were identified (S1). After out-of-scope references and non-publication material (S2) and duplicate records (S3) had been removed, 4,960 records remained.

A further 1,192 records were added from supplementary sources (S4): the general phrases, the interface-specific queries, citation tracing in OpenAlex and authors' publication lists. These sources were broad, so their results were filtered, mostly automatically, before being added: a record was kept if its title or abstract contained an LCS-related term in a relevant context or if it cited at least five publications in the collection. Some records from the interface-specific queries were removed after their titles or abstracts had been assessed.

The resulting 6,152 records were screened by title or abstract, and full texts were assessed as needed, by us or with the help of the semantic reader described in \hyperref[app:reader]{Appendix~\ref*{app:reader}}. If the title or abstract was inconclusive and the full text was unavailable, we considered, where possible, whether the publication cited confirmed LCS works, whether it was cited in earlier LCS reviews and whether its authors were associated with LCS research. None of these indications was sufficient on its own, and lack of access alone did not warrant exclusion. After technical exclusions (S5), 2,982 further records were excluded (S6): 2,276 were outside the scope of LCS research, 374 were of a type not covered by the bibliography, 180 were not in English and 152 were excluded for other reasons, such as duplicate or erroneous descriptions. For 271 of the out-of-scope records, the exclusion was approved after an automated search of the full text for the dictionary terms in \hyperref[app:reader]{Appendix~\ref*{app:reader}}.

\begin{figure}[!htbp]
\renewcommand{\thefigure}{C1}
\centering
\includegraphics[width=0.8\linewidth]{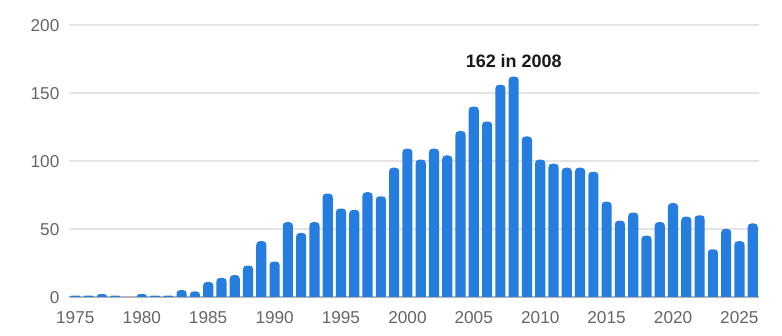}
\caption{LCS publications per year, created on 28 December 2026; the count for 2026 is incomplete}
\label{fig:per-year}
\end{figure}

\begin{figure}[!htbp]
\renewcommand{\thefigure}{C2}
\centering
\includegraphics[width=0.8\linewidth]{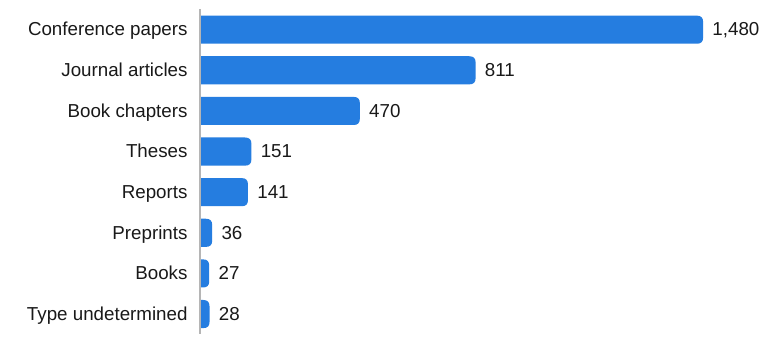}
\caption{LCS publications by type, created on 28 December 2026}
\label{fig:by-type}
\end{figure}

The LCS collection comprises 3,144 records. Of these, 1,935 do not appear in any of the 25 earlier lists, including 1,508 published by 2014. The largest earlier list contains 743 LCS-related works. All 25 lists together account for 38\% of the collection. Conference papers make up 1,480 records, journal articles 811 and book chapters 470. The remaining 383 are PhD and other theses, reports, preprints, books and records of undetermined type. \hyperref[app:overview]{Appendix~\ref*{app:overview}} shows the annual numbers of publications (\hyperref[fig:per-year]{Figure~\ref*{fig:per-year}}), their distribution by type (\hyperref[fig:by-type]{Figure~\ref*{fig:by-type}}) and the authors with the most publications (\hyperref[tab:authors]{Table~\ref*{tab:authors}}).

\begin{table}[!htbp]
\caption{Identification, screening and selection of LCS publications, as of 28 December 2026}
\label{tab:selection}
\small
\begin{tabularx}{\linewidth}{@{}Xrr@{}}
\toprule
\textbf{Stage} & \textbf{Change} & \textbf{Records remaining}\\
\midrule
S1 -- Distinct records from the search phrases, citation searches and other sources & & 14,146\\
S2 -- Out-of-scope references$^{\dagger}$ and non-publication material removed & ($-$398) & 13,748\\
S3 -- Duplicate records removed within and across sources & ($-$8,788) & 4,960\\
S4 -- Records added from supplementary sources, including citation tracing$^{\ddagger}$ & ($+$1,192) & 6,152\\
\midrule
S5 -- Technical exclusions identified during screening$^{\S}$ & ($-$26) & 6,126\\
S6 -- Records excluded after screening and eligibility assessment$^{\P}$ & ($-$2,982) & \textbf{3,144}\\
\bottomrule
\end{tabularx}\par\footnotesize
$^{\dagger}$ Entries in the reference lists of two books, a PhD thesis and a handbook chapter (\hyperref[app:additional]{Appendix~\ref*{app:additional}}) that were found to be unrelated to LCSs.
\par $^{\ddagger}$ General phrases, interface-specific queries, citation tracing in OpenAlex and authors' publication lists. Only records retained after filtering are counted.
\par $^{\S}$ Session descriptions, indexes and a misidentified book record.
\par $^{\P}$ Titles and/or abstracts were screened for 6,150 of the 6,152 records and full texts were assessed for 867; both were documented for 865. Of the 867 records assessed in full text, 512 were excluded and 355 were retained.
\end{table}

\section{Access and contributions}
The bibliography is available on a website hosted on GitHub at \url{https://ounold.github.io/LCSLivingBibliography/}. The full bibliography can be downloaded in BibTeX, RIS, CSL-JSON, CSV and PDF formats. Charts show the annual and cumulative numbers of publications and their distribution by type. A list of all authors with the number of their publications is also available.

At present, we accept contributions only by email at \href{mailto:olgierd.unold@pwr.edu.pl}{\texttt{olgierd.unold@pwr.edu.pl}}. Readers can suggest new records, report omissions and propose updates to existing records. A DOI, a URL or a bibliographic reference is sufficient to identify a publication. Each suggestion is checked for duplicates and for discrepancies in the bibliographic data. Suggested publications are assessed against the inclusion criteria, and proposed updates are decided case by case.

The website displays the latest version. The bibliography is distributed under the \href{https://creativecommons.org/licenses/by/4.0/}{Creative Commons Attribution 4.0 International licence (CC BY 4.0)}, which does not extend to the listed publications.

\section{Future plans}
So far, citations have been followed in Scite for selected publications and in OpenAlex for publications with a DOI, where, in most cases, references were considered only if at least two publications in the collection cited them. We plan to follow citations systematically, examining the reference lists of the included publications (backward snowballing) and the works that cite them (forward snowballing). The same eligibility criteria will be applied to newly identified publications, and both searches will be repeated for each addition until a round yields no further eligible publications.

Using a fixed version of the bibliography, we will examine how publication counts, venues and research themes have changed over time. One question is whether the year with the highest publication count depends on which sources are included, how publication dates are assigned and whether different versions of the same work are counted separately.

This analysis will guide the selection of representative LCS architectures for comparison. We plan to develop a metamodel that describes how each architecture represents rules, assigns credit and discovers new rules. 

Automation of the submission process is also planned. 

\section{Use of AI}
We used AI tools to assist with literature searches, check bibliographic metadata, identify possible duplicates and related versions of publications, and check records and full texts against the eligibility criteria. The tools also helped us develop the semantic reader described in \hyperref[app:reader]{Appendix~\ref*{app:reader}}, write scripts to process records and reconstruct the selection process from the curation logs, and edit the language of the manuscript. The tools used were OpenAI Codex and Anthropic's Claude. We made the final inclusion decisions and take responsibility for the bibliography and the manuscript.

\section{Limitations}
Although every effort has been made to make the bibliography complete and accurate, some relevant publications may have been missed, for example because several search interfaces returned incomplete results (\hyperref[sec:sources]{Section~\ref*{sec:sources}}). Records retrieved only with the general phrases or the interface-specific queries, by citation tracing in OpenAlex or from authors' publication lists were filtered, mostly automatically, before screening, so a relevant publication whose title and abstract do not name LCSs may have been removed. Some records may also contain errors in their bibliographic descriptions.

The full text was not assessed for every publication, in some cases because we had no access to it. For these publications, we relied on the title or the abstract and, where possible, also used other bibliographic information (whether they cite confirmed LCS works, whether they are cited in earlier LCS reviews and whether their authors are associated with LCS research). The bibliography may therefore include some publications that fall outside the scope of LCS research.

\bibliographystyle{unsrt}
\bibliography{cited,holland-sources,catalogue-source,prisma}

\clearpage
\appendix
\section{Search strategy and information sources}
\label{app:search}
\begingroup\small
\subsection{Bibliographic databases and search interfaces}
\begin{table}[!htbp]
\renewcommand{\thetable}{A1}
\caption{Records retrieved with the search phrases and by citation searches in Scite}
\label{tab:sources}
\footnotesize
\begin{tabularx}{\linewidth}{@{}Xrr@{}}
\toprule
\textbf{Database or search interface} & \textbf{Retrieved} & \textbf{Distinct}\\
\midrule
OpenAlex & 6,553 & 1,752\\
Google Scholar & 5,816 & 2,907\\
Semantic Scholar & 3,470 & 1,733\\
Scopus & 2,888 & 1,386\\
Web of Science & 1,446 & 1,007\\
Scite & 1,149 & 875\\
ScienceDirect & 1,003 & 505\\
IEEE Xplore & 571 & 396\\
Springer Nature Metadata & 566 & 281\\
Springer Nature Open Access & 9 & 4\\
\midrule
\textbf{Total} & \textbf{23,471} & \textbf{10,846}\\
\bottomrule
\end{tabularx}

\smallskip
Retrieved: all records, including repeated retrievals across queries. Distinct: different identifiers within each interface, before records were matched across sources. The counts for Scite include 909 records from citation searches (604 cited references and 305 citing papers). The 1,192 records added later in the selection process (stage S4 in \hyperref[tab:selection]{Table~\ref*{tab:selection}}) are not included.
\end{table}

Not all results could be retrieved. For the general phrases, ScienceDirect returned at most 5,000 records per query, and OpenAlex returned only part of the results for \emph{classifier systems}. For the interface-specific queries, retrieval was limited to the first 1,000 results per query in Crossref, the first 800 in CiNii and the first 100 in Google Scholar, where 31 of 40 queries reached the limit. One Semantic Scholar query was interrupted. Not all EBSCOhost results could be exported. Web of Science was searched through its API and, with one combined query, through its web interface. For the interface-specific queries, the API did not accept a language restriction. Scite was searched with the five initial phrases only; it returned 240 of 378 results for the first phrase, and the other four queries ended in errors. CORE\footnote{\url{https://core.ac.uk/}} was also queried, but its searches did not complete and its records were not used.

\subsection{Search phrases and queries}
\label{app:queries-text}
\hyperref[tab:phrases]{Table~\ref*{tab:phrases}} lists the five initial and 24 additional search phrases. The five initial phrases were searched more than once, and only the last search is counted. The counts include repeated retrievals of the same record. A zero indicates that no records were logged for that phrase. The search fields and syntax varied across interfaces.

\begin{table}[!htbp]
\renewcommand{\thetable}{A2}
\caption{Search phrases and records retrieved before deduplication}
\label{tab:phrases}
\footnotesize
\begin{tabularx}{\linewidth}{@{}>{\raggedright\arraybackslash}Xr@{\hspace{1.8em}}>{\raggedright\arraybackslash}Xr@{}}
\toprule
\textbf{Phrase} & \textbf{Records} & \textbf{Phrase} & \textbf{Records}\\
\midrule
\multicolumn{4}{@{}l}{\textbf{Initial phrases (5)}}\\
learning classifier system & 10,108 & accuracy-based classifier & 408\\
learning classifier systems & 6,524 & xcs classifier system & 1,417\\
anticipatory classifier & 906 &  & \\
\midrule
\multicolumn{4}{@{}l}{\textbf{Additional phrases (24)}}\\
zeroth level classifier system & 225 & GAssist learning classifier & 10\\
accuracy-based learning classifier system & 317 & HEROS rule learning & 0\\
XCSF learning classifier system & 52 & Kolmogorov-Arnold classifier system & 4\\
UCS learning classifier system & 4 & Bayesian learning classifier system & 19\\
semi-supervised learning classifier system & 6 & learning classifier system without genetic algorithm & 2\\
anticipatory classifier system & 234 & Pittsburgh learning classifier system & 105\\
ACS2 classifier system & 2 & learning classifier system theory & 10\\
grammar-based classifier system & 120 & learning classifier system formalization & 0\\
genetics-based machine learning & 1,752 & learning classifier system taxonomy & 0\\
evolutionary rule-based machine learning & 127 & learning classifier system architecture & 29\\
ExSTraCS & 154 & learning classifier system convergence & 1\\
BioHEL learning classifier & 6 & learning classifier system framework & 20\\
\midrule
\multicolumn{3}{@{}l}{\textbf{Total before deduplication}} & \textbf{22,562}\\
\bottomrule
\end{tabularx}
\end{table}

The two general phrases, \emph{classifier system} and \emph{classifier systems}, retrieved many records outside the scope of this bibliography. The 177 interface-specific queries are grouped by subject in \hyperref[tab:queries]{Table~\ref*{tab:queries}}. In several interfaces, a query was split by publication period. The EBSCOhost and ProQuest queries combined several of the subjects.

\begin{table}[!htbp]
\renewcommand{\thetable}{A3}
\caption{Interface-specific queries by subject}
\label{tab:queries}
\footnotesize
\begin{tabularx}{\linewidth}{@{}>{\raggedright\arraybackslash}Xr@{}}
\toprule
\textbf{Subject of the queries} & \textbf{Queries}\\
\midrule
\emph{classifier system(s)}, alone or combined with terms such as \emph{genetic algorithm}, \emph{reinforcement learning} and \emph{Holland} & 57\\
\emph{learning classifier system(s)} & 6\\
\emph{fuzzy classifier system} & 14\\
Names of algorithms: XCS, XCSF, XCSR, ZCS, ACS2 and \emph{anticipatory classifier system} & 32\\
\emph{bucket brigade} & 15\\
Michigan and Pittsburgh approaches & 25\\
\emph{genetics-based machine learning} and \emph{evolutionary rule learning} & 12\\
Names of other systems and variants, such as BioHEL, ExSTraCS, GAssist and \emph{supervised classifier system} & 8\\
Publications with \emph{learning classifier system} in their reference lists (Scopus) & 1\\
Japanese and French names of classifier systems & 3\\
Title search of the DBLP data dump & 1\\
Combined queries in EBSCOhost, ProQuest and the Web of Science web interface & 3\\
\midrule
\textbf{Total} & \textbf{177}\\
\bottomrule
\end{tabularx}
\end{table}

Citations were traced in OpenAlex by retrieving the works citing publications in the collection, the works cited by at least two of them and the works citing or cited by 184 newly identified publications. The publication lists of authors with at least three publications in the collection were taken from the DBLP data dump, and the listed works that had a DOI and had not already been retrieved were obtained from OpenAlex.

The general phrases, the interface-specific queries, citation tracing in OpenAlex and authors' publication lists together supplied the 1,192 records added at stage S4 of \hyperref[tab:selection]{Table~\ref*{tab:selection}}. This is the number retained after filtering and removal of duplicates; the numbers of records retrieved from these sources before filtering are not reported.

\subsection{Other sources}
\label{app:additional}
The 3,300 records from other sources fall into five groups. The reference lists of ten works in \hyperref[tab:lcs-references]{Table~\ref*{tab:lcs-references}} supplied 1,531 records~\cite{kovacsLearningClassifierSystems1999,sigaudLearningClassifierSystems2007,lanziLearningClassifierSystems2008,urbanowiczLearningClassifierSystems2009,bullBriefHistoryLearning2015,patzelOverviewLCSResearch2020,patzelOverviewLCSResearch2021,heiderOverviewLCSResearch2022,siddiqueSurveyLearningClassifier2024,schonbernerRecentAdvancesEvolutionary2026}. A further 1,408 came from the reference lists of two books~\cite{butzRuleBasedEvolutionaryOnline2006,unoldEwolucyjneWnioskowanieGramatyczne2006}, a PhD thesis~\cite{urbanowiczDetectionCharacterizationEpistasis2012} and a handbook chapter~\cite{kovacsGeneticsBasedMachineLearning2012}. Our Zotero library supplied 179, and subsequent checks of the lists in \hyperref[tab:lcs-references]{Table~\ref*{tab:lcs-references}} against the collection 98. The remaining 84 were individual additions, some of them from authors' publication lists, or came from checks of search results, proceedings and metadata.

\par\endgroup
\section{AI-assisted assessment of full texts}
\label{app:reader}

The semantic reader is not a large language model used as it stands. It is a skill that we developed for such a model: written instructions, the eligibility criteria and the dictionary described below, together with scripts that select passages from the extracted text of a paper and check the result. The model reads the selected passages, in a manner similar to retrieval-augmented generation, and proposes an assessment supported by quoted passages.

The search phrases and queries in \hyperref[app:search]{Appendix~\ref*{app:search}} were used to retrieve records. A separate dictionary helped locate passages for assessment. The dictionary evolved during curation. Version 2.3 contained 48 active entries, grouped by their role in screening (\hyperref[tab:dictionary]{Table~\ref*{tab:dictionary}}).

\begin{table}[!htbp]
\renewcommand{\thetable}{B1}
\caption{Dictionary entries by role in screening}
\label{tab:dictionary}
\small
\renewcommand{\arraystretch}{1.2}
\begin{tabularx}{\linewidth}{@{}lX@{}}
\toprule
\textbf{Group} & \textbf{Dictionary entries}\\
\midrule
A. Specific terms (21) & learning classifier system, XCS, XCSF, XCSI, XCSR, XCSM, XCS2, XCSFG, ZCS, ZCS-DM, ACS2, GAssist, GABIL, BioHEL, ExSTraCS, EPLCS, BEACS, ATNoSFERES, anticipatory classifier system, SupRB, YACS\\
\addlinespace
B. General term (1) & classifier system\\
\addlinespace
C. Ambiguous terms (10) & LCS, UCS, ACS, GCS, ALCS, MACS, CS-1, SAMUEL, Michigan, Pittsburgh\\
\addlinespace
D. Supporting terms (16) & bucket brigade, credit assignment algorithm, accuracy-based fitness, strength-based, STREAMLINE, organic computing, match set, action set, prediction array, macroclassifier, default hierarchy, multiplexer, Woods environment, animat, niche GA, classifier population\\
\bottomrule
\end{tabularx}
\end{table}

\paragraph{Locating passages}
The search routine normalised spelling variants introduced by line breaks and PDF text extraction. It distinguished hits in the body of the paper from those in the reference list. Group~A identified names of the family and individual algorithms. The general term in group~B required corroboration. Terms in groups~C and~D helped interpret the context. For example, the acronym \emph{LCS} alone was insufficient to establish relevance.

\paragraph{Reading the paper}
The semantic reader checked the identity of the document and the quality of the extracted text. A later revision of the procedure allowed a two-stage assessment. The first stage covered the opening pages, abstract, introduction, discussion or conclusions, the end of the main text and the complete reference list, where available. It also covered the first occurrence of each term and its surrounding pages, pages with frequent matches and passages relevant to the distinction between LCSs and other forms of genetics-based machine learning.

The procedure required a full reading if the first selection covered at least 60\% of the text, if extraction was poor or if the evidence was ambiguous. Other reasons for reading the entire paper included a comparison with an LCS, a possible mismatch in document identity or evidence elsewhere in the paper that might overturn a preliminary exclusion.

\paragraph{Assessing relevance}
The assessment addressed the role of the LCS in the work. For example, a paper might implement an LCS, compare it with another method or simply cite a paper on LCSs. A citation alone did not establish relevance. The semantic reader recorded the passages supporting the assessment, their page numbers and possible counterevidence. Our scripts checked reading coverage, document identity and consistency with earlier decisions. We reviewed the recommendations and deferred uncertain cases. Preparing the text for reading was recorded separately from assessing its content.

\section{Overview of the collection}
\label{app:overview}

The figures reproduce charts from the website for the 3,144 records in the collection.

\begin{table}[!htbp]
\renewcommand{\thetable}{C1}
\caption{Authors with at least ten publications in the collection, as of 28 December 2026}
\label{tab:authors}
\footnotesize\setlength{\tabcolsep}{4pt}
\begin{tabularx}{\linewidth}{@{}Xr@{\hspace{1.5em}}Xr@{\hspace{1.5em}}Xr@{}}
\toprule
\textbf{Author} & \textbf{Publications} & \textbf{Author} & \textbf{Publications} & \textbf{Author} & \textbf{Publications}\\
\midrule
Bull, L. & 147 & Chen, A.-P. & 24 & Nishizaki, I. & 13\\
Takadama, K. & 115 & Grefenstette, J. J. & 24 & Schmeck, H. & 13\\
Butz, M. V. & 113 & Pätzel, D. & 24 & Stone, C. & 13\\
Lanzi, P. L. & 110 & Stalph, P. O. & 24 & Hercog, L. M. & 12\\
Browne, W. N. L. & 106 & Barry, A. M. & 21 & Herkersdorf, A. & 12\\
Goldberg, D. E. & 88 & Homaifar, A. & 20 & Inoue, H. & 12\\
Kovacs, T. & 65 & Katai, O. & 20 & Liu, Y. & 12\\
Wilson, S. W. & 63 & Sastry, K. & 20 & Molina, J. M. & 12\\
Bacardit, J. & 56 & Bagnall, A. J. & 18 & Müller-Schloer, C. & 12\\
Hähner, J. & 56 & Bonarini, A. & 18 & Preen, R. J. & 12\\
Urbanowicz, R. J. & 55 & Drugowitsch, J. & 18 & Sanchis, A. & 12\\
Nakata, M. & 47 & Hamzeh, A. & 18 & Sanza, C. & 12\\
Unold, O. & 45 & Booker, L. B. & 17 & Sette, S. & 12\\
Bernadó-Mansilla, E. & 43 & Casillas, J. & 17 & Shao, J. & 12\\
Llorà, X. & 42 & Colombetti, M. & 17 & Tomlinson, A. & 12\\
Zhang, M. & 42 & Pinngern, O. & 17 & Davis, L. & 11\\
Smith, R. E. & 41 & Siddique, A. & 17 & Escazut, C. & 11\\
Fogarty, T. C. & 39 & Tatsumi, T. & 17 & Isasi, P. & 11\\
Shimohara, K. & 39 & Forrest, S. & 16 & Kharbat, F. F. & 11\\
Iqbal, M. & 38 & Gérard, P. & 16 & Sen, S. & 11\\
Carse, B. & 37 & Hurst, J. & 16 & Seredyński, F. & 11\\
Sigaud, O. & 37 & Lokan, C. & 16 & Stout, M. & 11\\
Orriols-Puig, A. & 36 & Pipe, A. G. & 16 & Tamee, K. & 11\\
Terano, T. & 35 & Valenzuela-Rendón, M. & 16 & Von Zuben, F. J. & 11\\
Moore, J. H. & 32 & Hsiao, T.-C. & 15 & Westerdale, T. H. & 11\\
Holland, J. H. & 31 & Rahmani, A. T. & 15 & Xue, B. & 11\\
Abbass, H. A. & 30 & Rejeb, L. & 15 & Abedini, M. & 10\\
Loiacono, D. & 30 & Duthen, Y. & 14 & Hayamizu, Y. & 10\\
Krasnogor, N. & 29 & Herrera, F. & 14 & Kirley, M. & 10\\
Stein, A. & 29 & Ishibuchi, H. & 14 & Knittel, A. & 10\\
Dorigo, M. & 28 & Nakasuka, S. & 14 & Liepins, G. E. & 10\\
Heider, M. & 27 & Riolo, R. L. & 14 & Mitkas, P. A. & 10\\
Holmes, J. H. & 26 & Santos, M. F. & 14 & Muruzábal, J. & 10\\
Stolzmann, W. & 26 & Wada, A. & 14 & Nguyen, T. B. & 10\\
Tomforde, S. & 26 & Al-Sharafat, W. S. & 13 & Oh, J. C. & 10\\
Garrell, J. M. & 25 & Dam, H. H. & 13 & Rosenbauer, L. & 10\\
Satō, H. & 25 & Énée, G. & 13 & Schulenburg, S. & 10\\
Shafi, K. & 25 & Gao, Y. & 13 & Starita, A. & 10\\
Shiraishi, H. & 25 & Hayashida, T. & 13 &  & \\
\bottomrule
\end{tabularx}\par
Each publication counts once for each of its authors. Variant spellings of an author's name were combined. Authors with identical names are not distinguished.
\end{table}

\end{document}